\documentclass[a4paper, 10pt, conference]{ieeeconf}      
\usepackage{booktabs} 
\usepackage{makecell} 
\IEEEoverridecommandlockouts                              

\usepackage[colorlinks,urlcolor=blue,linkcolor=blue,citecolor=blue]{hyperref}

\usepackage{color,array}
\usepackage{amsmath,amssymb,amsfonts}
\usepackage{algorithmic}
\usepackage{graphicx}
\usepackage{xcolor}
\usepackage{cite}
\usepackage{hyperref}
\usepackage{mathtools}
\usepackage[mathscr]{euscript}
\usepackage{comment}

\usepackage{nicefrac}
\usepackage{float}
\usepackage[ruled,vlined]{algorithm2e}

\newcommand{\eS}{\mathcal{S}}
\newcommand{\eA}{\mathcal{A}}

\newcommand{\tton}[1]{\overline{\theta}^{tr}_{#1}}
\newcommand{\twon}[1]{\overline{\theta}^{wo}_{#1}}

\newcommand{\gton}[1]{\nabla_\theta \ell^{tr}_{#1}}
\newcommand{\gwon}[1]{\nabla_\theta \ell^{wo}_{#1}}

\newtheorem{theorem}{Theorem}
\newtheorem{lemma}{Lemma}
\title{\LARGE \bf
Do We Need Target Networks in Deep Q-Learning? \\
\large{Comparing targetless DQN with classical DDQN}
}

\author{Arunselvan Ramaswamy$^{1}$ and Anton Linder$^{2}$ 
\thanks{$^{1}$Arunselvan Ramaswamy is with the Department of Industrial Engineering and Operations Research, Indian Institute of Technology Bombay, Mumbai, India. 
        {\tt\small arunselvan@iitb.ac.in}}%
\thanks{$^{2}$Anton Linder is with the Department of Mathematics and Computer Science, Karlstad University, Karlstad, Sweden.
        {\tt\small anton.linder@kau.se}}%
}

\begin{document}

\maketitle
\thispagestyle{empty}
\pagestyle{empty}

\begin{abstract}
We analyze the role of a target network in finding an optimal policy in Deep Q-Learning, an important Deep Reinforcement Learning (DeepRL) algorithm. It is generally regarded as a key component of a successful implementation. We mathematically compare the performance of the DQL with and without a target network in various learning scenarios. We do this by presenting a finite-time analysis for online DQL. We calculate the rate at which the two policies, with and without a target network, diverge. We show that the rate is governed by the average Euclidean distance between the state-actions explored by the two versions. We also found that dropping the target network after some initial training does not affect the quality of the policy found. Surprisingly, we found that dropping the target network reduces training variance, boosting numerical stability in the later training stages. A target network is used by Double Deep Q-Learning (DDQL), a popular variant of DQL, to mitigate the overestimation (of the Q-function) problem. We show that this mitigation is only transient, and they both have identical asymptotic performance. To summarize, our analyses suggest that a target network only contributes to numerical stability, not towards finding an optimal policy or in mitigating the overestimation problem.
\end{abstract}

\section{INTRODUCTION}

 \label{sec_introduction}

Deep Q-Learning (DQL) is a deep learning variant of the traditional Q-Learning algorithm that uses a Deep Neural Network (DNN), called the Deep Q-Network (DQN), to approximate the optimal Q-function. The DQN is trained through repeated interactions with a simulator or the real environment, to minimize the squared Bellman loss:
\begin{equation}
     \label{eq_squared_Bellman_loss}
      \bigg(Q(x,a;\theta) - [r(x,a) + \max \limits_{a'\in \eA} \ Q(x',a';\theta^-)]\bigg)^2,
\end{equation}
where $\theta$ represents the DQN weights, $\theta^-$ is the target network weight vector, $a$ is the action picked at state $x$ that causes the system to transition to state $x'$, $r(x,a)$ is the feedback associated with picking action $a$ at state $x$, $Q(x,a;\theta)$ and $Q(x,a;\theta^-)$ are the parameterizations of the Q-function using the DQN and target network, respectively. A target network is essentially a copy of the DQN. While the DQN is updated at every time step of training, the target network is updated - to synchronize with the DQN weights - once every $T > 1$ steps. Empirically, using a target network has been shown to improve numerical stability during training \cite{mnih2015human}. DQL with a target network is said to solve the so called ``moving target problem'' \cite{rohwer1989moving}.
While they have been shown empirically to be helpful, target networks also come at a cost.
In practice, using a target network entails keeping an extra copy of the DQN, doubling storage usage. 

In this paper, we analyze the target network technique commonly used in DQL.  
Specifically, we address these main points:
\begin{itemize}
\item \emph{We calculate a bound on the rate of divergence of the policies found by DQL with and without a target network. We show that it is a function of the average Euclidean distances between the state-actions explored by the two versions.} 
\item \emph{We show that the main contribution of a target network is numerical stability and that the target network can be completely dropped after a pre-training phase.}
\item \emph{We apply this analysis to Double Deep Q-Learning (DDQL) and show that its advantage is only transient and vanishes asymptotically. That is, it does not provably find a policy that is better than DQN.}
\end{itemize}

 \section{Deep Q-learning using target networks}\label{sec_target}
In Deep Q-Learning (DQL), a neural network called the Deep Q-Network is iteratively trained as follows:
\begin{equation} \label{eq_dqn}
\theta_{t+1} = \theta_t - \gamma_t \nabla_\theta \ell_t,
\end{equation}
where $\theta_t \in \mathbb{R}^d$ is the DQN weight-vector at time $t$, $\{\gamma_t\}_{t \ge 0}$ is the chosen learning rate, and $\ell_t$ is the loss at time $t$.
\begin{equation} \label{eq_l_t}
\begin{split}
    \ell_t = \frac{1}{2 M} \sum \limits_{j=1}^M ( R_{j,t} + \alpha \max \limits_{a' \in  \mathcal{A}}Q(X'_{j,t}, a'; \theta_{t^-}) - \\ Q(X_{j,t}, A_{j,t}; \theta_t) )^2.
\end{split}
\end{equation}
Where $Q$, $R$, and $A$ are the Q-value, reward, and action as normally observed in Reinforcement Learning (RL) literature. 
$\theta_{t^-}$ in \eqref{eq_dqn} represents the target network weight-vector at time $t$. Recall that a target network is a copy of the DQN that is only updated every $T$ timesteps.

\subsection{Assumptions} \label{sec_assumptions}
We now present the assumptions involved in our analysis.
\begin{itemize}
\item[(A1)] The Deep Q-Network is built using activation functions that are twice continuously differentiable, e.g., Gaussian Error Linear Unit (GELU) and sigmoid.  
\item[(A2)] Almost surely $\underset{t \ge 0}{\sup} \ \lVert \theta_t \rVert < \infty$ and $\underset{t \ge 0}{\sup} \ \lVert x_t \rVert < \infty$.
\item[(A3)] $\sum \limits_{t \ge 0} \gamma_t = \infty$ and $\sum \limits_{t \ge 0} \gamma_t^2 < \infty$.
\item[(A4)] The reward function $r: \mathcal{S} \times \mathcal{A} \to \mathbb{R}_+$ is continuous.
\end{itemize}
The above assumptions are standard in the theory of stochastic approximation algorithms, a general class of iterative algorithms, of which DeepRL can be viewed as a special case. They cover a vast majority of the DeepRL implementations.  

\subsection{Asymptotics of using a target network} \label{sec_target}
Before the main results, we present a few auxiliary lemmas. Since these lemmas are technical and lack intuition, the reader may skip the section and refer back as and when they appear in the analysis.

\begin{lemma}
\label{target_Q_bounded}
\begin{enumerate}[label=(\alph*)]
\item $\underset{t \ge 0}{\sup} \ \underset{s \ge 0}{\sup} \ \max \limits_{a \in \mathcal{A}} \lvert Q(x_s, a; \theta_t) \rvert < \infty$ a.s.
\item $\sup \limits_{t \ge 0} \ \sup \limits_{s \ge 0} \max \limits_{a \in \eA} \ \lVert \nabla_\theta Q(x_s, a; \theta_t) \rVert < \infty$ a.s.
\end{enumerate}
\end{lemma}
\begin{proof}
Let us first focus on \textit{(a)}. By (A1) and the fact that activations are combined using additions and multiplications, we have that the DQN is itself twice continuously differentiable. 
From (A2) we have that the trajectories $\{\theta_t\}$ and $\{x_t\}$ almost surely lie in compact sets $\hat{\mathcal{K}}\subset \mathbb{R}^n$ and $\hat{\mathcal{S}}\subset{S}$, respectively.
Hence,
$\sup_{x \in \hat{\mathcal S}, \theta \in \hat{\mathcal K}} \max_{a \in \mathcal{A}} |Q(x,a;\theta)| < \infty \quad \text{a.s.}$,
which implies (a).
For (b), since $Q$ is twice continuously differentiable in $\theta$, $\nabla_\theta Q(x,a;\theta)$ is continuous in $(x,\theta)$. Therefore, $(x,\theta) \mapsto \max_{a \in \mathcal{A}} \|\nabla_\theta Q(x,a;\theta)\|$ is continuous. Using the same compactness argument as above, (b) follows.

\end{proof}

The derivative of the loss function $\ell_t$ (see \eqref{eq_l_t}) is given by:
\begin{align} \label{eq_l_t_derivative}
\nabla_\theta \ell_t = \frac{1}{M} \sum \limits_{j=1}^M \bigg( R_{j,t} + \alpha \max \limits_{a' \in  \mathcal{A}}Q(X'_{j,t}, a'; \theta_{t^-}) - \nonumber  \\ Q(X_{j,t}, A_{j,t}; \theta_t) \bigg)  \nabla_\theta Q(X_{j,t}, A_{j,t}; \theta_t) .
\end{align}
Now, observe that $\sup \limits_{t \ge 0} \nabla_\theta \ell_t < \infty$ a.s. To see this, from Lemma~\ref{target_Q_bounded} we have that both $Q$ and $\nabla_\theta Q$ are almost surely bounded. The reward function is also bounded as a consequence of (A4).

\begin{lemma}\label{target_lemma2}
$
\lim \limits_{t \to \infty} \ \sup \limits_{s \ge 0} \max \limits_{a \in \mathcal{A}} \lvert Q(x_s,a;\theta_t) - Q(x_s,a;\theta_{t+1}) \rvert = 0.
$
\end{lemma}
\begin{proof}

In order to move from the local Lipschitz property to a global one, we need to utilize the stability assumption (A2). Let $\hat{\eS} \subset \eS$ and $\hat{\mathcal{K}} \subset \mathbb{R}^d$ be two (sample path dependent) compact sets such that $x_t \in \hat{\eS}$ and $\theta_t \in \hat{\mathcal{K}}$ for $t \ge 0$. From this, we obtain a sample path dependent $L$ such that $\sup \limits_{x \in \hat{\eS}} \ \max \limits_{a \in \eA} \ \lvert Q(x,a;\theta) - Q(x,a;\hat{\theta}) \rvert \le L \lVert \theta - \hat{\theta}  \rVert$, where $\theta, \hat{\theta} \in \mathcal{K}$. Hence, $\sup \limits_{s \ge 0} \max \limits_{a \in \mathcal{A}} \lvert Q(x_s,a;\theta_t) - Q(x_s,a;\theta_{t+1}) \rvert \le L \lVert \theta_t - \theta_{t+1}  \rVert$. The statement of the lemma will follow if we show that $\lim \limits_{t \to \infty} \lVert \theta_t - \theta_{t+1}  \rVert = 0$.

Using \eqref{eq_dqn}, we get that:
$$
 \lVert \theta_t - \theta_{t+1}  \rVert \le \gamma_t \lVert \nabla_\theta \ell_t \rVert.
 $$
 From the arguments following Lemma~\ref{target_Q_bounded} we have that $\sup \limits_{t \ge 0} \lVert \nabla_\theta \ell_t \rVert < \infty$ a.s. Further, in (A3) we assumed that $\sum \limits_{t \ge 0} \gamma_t ^2 < \infty,$ this can only happen when $\lim \limits_{t \to \infty} \gamma_t^2 =0,$ hence we get $\lim \limits_{t \to \infty} \gamma_t = 0$. Hence, almost surely, $\lim \limits_{t \to \infty}\ \gamma_t \lVert \nabla_\theta \ell_t \rVert = 0$, furthermore $\lim \limits_{t \to \infty}\ \lVert \theta_t - \theta_{t+1}  \rVert = 0$.
 
\end{proof}

An important implication of Lemma~\ref{target_lemma2} that will later come in handy is that $\lim \limits_{t \to \infty} \ \max \limits_{a \in \mathcal{A}} \lvert Q(x_t,a;\theta_t) - Q(x_t,a;\theta_{t-1}) \rvert = 0.$

\begin{lemma}\label{target_lemma3}
$\lim \limits_{t \to \infty} \sup \limits_{s \ge 0} \lvert Q(x_s, a_t^s; \theta_t) - Q(x_s, a_{t+1}^s; \theta_{t+1}) \rvert = 0$, \\ where $a_t^s \coloneqq \underset{a \in \eA}{\text{argmax}}\ Q(x_s, a; \theta_t)$, $t \ge 0$.
\end{lemma}
\begin{proof}

First, we claim that
$ \lvert Q(x_s, a_t^s; \theta_t) - Q(x_s, a_{t+1}^s; \theta_{t+1}) \rvert \le \max \limits_{a \in \eA} \lvert Q(x_s, a; \theta_t) - Q(x_s, a; \theta_{t+1}) \rvert$. To see this, we first observe that $Q(x_s, a_{t+1}^s; \theta_{t+1}) \ge Q(x_s, a_{t}^s; \theta_{t+1})$.
Using this, we can show that: $$Q(x_s, a_t^s; \theta_t) - Q(x_s, a_{t+1}^s; \theta_{t+1}) \le Q(x_s, a_t^s; \theta_t) - Q(x_s, a_{t}^s; \theta_{t+1}).$$ Further, 
$Q(x_s, a_t^s; \theta_t) - Q(x_s, a_{t}^s; \theta_{t+1}) \le \max \limits_{a \in \eA} \lvert Q(x_s, a; \theta_t) - Q(x_s, a; \theta_{t+1}) \rvert.$
In a similar manner, we can see that $-(Q(x_s, a_t^s; \theta_t) - Q(x_s, a_{t+1}^s; \theta_{t+1})) \le Q(x_s, a_{t+1}^s; \theta_{t+1}) - Q(x_s, a_{t+1}^s; \theta_{t}).$ Again, $-(Q(x_s, a_t^s; \theta_t) - Q(x_s, a_{t+1}^s; \theta_{t+1})) \le  \max \limits_{a \in \eA} \lvert Q(x_s, a; \theta_t) - Q(x_s, a; \theta_{t+1}) \rvert.$ The claim now directly follows.
Hence, we have the following:
\begin{align}
 \sup \limits_{s \ge 0} \lvert Q(x_s, a_t^s; \theta_t) - Q(x_s, a_{t+1}^s; \theta_{t+1}) \rvert \le \nonumber \\ \sup \limits_{s \ge 0} \max \limits_{a \in \mathcal{A}} \lvert Q(x_s,a;\theta_t) - Q(x_s,a;\theta_{t+1}) \rvert
 \label{eq_lemma3_1}
\end{align}
The right-hand side of \eqref{eq_lemma3_1} tends to $0$ as $t \to \infty$ as a consequence of Lemma~\ref{target_lemma2}.

\end{proof}

We are now ready to present the final technical lemma.
\begin{lemma} \label{target_lemma4}
$\lim \limits_{t \to \infty} \sup \limits_{x \in \hat{S}} \ \lvert \max \limits_{a \in \eA} Q(x,a;\theta_t) - \max \limits_{a \in \eA} Q(x,a;\theta_{t^-})\rvert = 0$, where $\hat{S}$ is a sample path dependent compact set such that $\{x_t\}_{t \ge 0} \subset \hat{S}$ a.s.
\end{lemma}
\begin{proof}
First note that,
$ \lvert \max \limits_{a \in \eA} Q(x,a;\theta_t) - \max \limits_{a \in \eA} Q(x,a;\theta_{t^-})\rvert 
\le \sum \limits_{s = t^-}^{t-1} \lvert Q(x,a_s^x; \theta_{s}) - Q(x,a_s^x; \theta_{s+1}) \rvert,
$
where $a_s^x \coloneqq \underset{a \in \eA}{\text{argmax}} \ Q(x,a;\theta_s)$. Taking the supremum over $\hat{S}$ on both sides, we get:
\begin{align}
 \sup \limits_{x \in \hat{S}}\ \lvert \max \limits_{a \in \eA} Q(x,a;\theta_t) - \max \limits_{a \in \eA} Q(x,a;\theta_{t^-})\rvert 
\le \nonumber \\ \sum \limits_{s = t^-}^{t-1} \left( \sup \limits_{x \in \hat{S}}\  \lvert Q(x,a_s^x; \theta_{s}) - Q(x,a_s^x; \theta_{s+1}) \rvert \right),
\label{eq_lemma4}
\end{align}
As $t \to \infty$, we have that $s \to \infty$ for $t^-\le s \le t$, since $t - t^- \le T < \infty$, each summand converges to zero by Lemma~\ref{target_lemma3}; hence, the entire sum converges to zero as $t\to\infty$. The results follow. 

\end{proof}

We are now ready to analyze the role of a target network when training a DQN.

\section{Role of target networks in online learning} \label{sec_same_actions}

We assume that there is an initial warm-up phase ($T_w$ timesteps) during which the DQN weights are updated using a target network, in accordance with \eqref{eq_dqn}. Let us represent the weights in the online training phase, with and without a target network, using $\tton{}$ and $\twon{}$, respectively.
Each DQN weight vector is updated using minibatches generated from its interaction history. Hence, at time $T_w$, $\tton{T_w} = \twon{T_w}$.
For $t \ge T_w$, the two DQN weight updates are given by
\begin{equation}
\begin{split}
\tton{t+1} = \tton{t} - \gamma_t \gton{t}, \  \text{and},\ 
\twon{t+1} = \twon{t} - \gamma_t \gwon{t}
\end{split}
\end{equation}
where $\gton{t}$, and $\gwon{t}$ is similar to \eqref{eq_l_t_derivative}. Replace $\theta_{t^-}$ and $\theta_t$ with $\tton{t^-}$ and $\tton{t}$, respectively, in the former case; replace both with $\twon{t}$ in the latter case.

We are interested in the question: \textit{how does $\lVert \tton{t} - \twon{t} \rVert$ evolve as $t \to \infty$, $t > T_w$?} Since the policies are directly dependent on the DQN weights, in effect, we study the rate at which the two policies (with and without target networks) evolve in relation to one another. For analysis, we assume a variant of (A2)
\begin{itemize}
\item[(A2$'$)] Almost surely, $\sup \limits_{t \ge 0} \left\lVert \tton{t} \right\rVert < \infty$, $\sup \limits_{t \ge 0} \left\lVert \twon{t} \right\rVert < \infty$, $\sup \limits_{t \ge 0} \left\lVert x_t \right\rVert < \infty$ and $\sup \limits_{t \ge 0} \left\lVert \hat{x}_t \right\rVert < \infty.$
\end{itemize}
In the above, $\{x_t\}_{t \ge 0}$ are the states encountered when training the DQN weights using a target network, and $\{\hat{x}_t\}_{t \ge 0}$ are the states encountered when training the DQN weights without a target network. 
It follows from (A2$'$) that there exist sample path dependent compact sets $\eS_c \subset \eS$ and $\mathcal{K} \subset \mathbb{R}^d$ such that $x_t, \hat{x}_t \in \eS_c$ and $\tton{t}, \twon{t} \in \mathcal{K}$ for $t \ge 0$. 

Using (A1) and Lemma~9 of \cite{ramaswamy2021dqn}, we get that $Q$ is twice continuously differentiable in the $\theta$ coordinate. It can be similarly shown that $Q$ is twice continuously differentiable in the $x$ coordinate. Hence, $\nabla Q$ is Lipschitz continuous in the $\theta$ and $x$ coordinates when restricted to compact sets $\eS$ and $\mathcal{K}$. The Lipschitz constants are sample path dependent. Since $\mathcal{A}$ is a finite set, it is compact metrizable, and $\nabla Q$ is Lipschitz continuous with constant $L$ in the $a$ coordinate. Without loss of generality, we assumed that $L$ is the Lipschitz constant in all three coordinates. We begin our analysis with a couple of technical lemmas.
\begin{lemma}\label{online_lemma_gradQ}
$\lVert \nabla_\theta Q(x,a; \theta) - \nabla_\theta Q(x',a';\theta') \rVert \le L(\lVert x - x' \rVert + \lVert a - a' \rVert + \lVert \theta - \theta' \rVert)$, where $x, x' \in \eS_c$, $a, a' \in \eA$ and $\theta, \theta' \in \mathcal{K}$.
\end{lemma}
\begin{proof}
Add and subtract $\nabla_\theta Q(x,a; \theta')$.
Then, by the triangle inequality,
\begin{multline} \label{gradQ_1}
\lVert \nabla_\theta Q(x,a; \theta) - \nabla_\theta Q(x',a';\theta') \rVert \le \\ \lVert \nabla_\theta Q(x,a; \theta) - \nabla_\theta Q(x,a;\theta') \rVert + \\ \lVert \nabla_\theta Q(x,a; \theta') - \nabla_\theta Q(x',a';\theta') \rVert.
\end{multline}
Using the Lipschitz continuity of $\nabla_\theta Q$ in $\theta$ and $(x,a)$ yields.
$\lVert \nabla_\theta Q(x,a; \theta) - \nabla_\theta Q(x',a';\theta') \rVert \le L(\lVert x - x' \rVert + \lVert a - a' \rVert + \lVert \theta - \theta' \rVert)$, completing the proof. 

\end{proof}

\begin{lemma} \label{online_lemma_gradQ1}
$\lVert g(x,a,y,\theta) - g(x',a',y',\theta') \rVert \le$ $\kappa(1 + (\lVert x - x' \rVert + \lVert a - a' \rVert + \lVert \theta - \theta' \rVert)),$ where $g(x,a,y,\theta) \coloneqq \left(r(x,a) + \alpha \max \limits_{\overline{a} } Q(y,\overline{a}; \theta) - Q(x,a;\theta) \right) \nabla_\theta Q(x,a;\theta)$, $0< \kappa < \infty$, $x,x',y,y' \in \eS_c$ and $\theta, \theta' \in \mathcal{K}$.
\end{lemma}
\begin{proof}

Using (A2$'$) and (A4), we get a sample path dependent constant, $0 < \kappa_1 < \infty$, such that
\begin{enumerate}
\item $\left\lvert r(x,a) + \alpha \max \limits_{\overline{a} } Q(y,\overline{a}; \theta) - Q(x,a;\theta) \right\rvert \le  \kappa_1$; 


\item $\left\lVert \nabla_\theta Q(x,a;\theta) \right\rVert \le \kappa_1$;  $\left\lVert \nabla_\theta Q(x',a';\theta') \right\rVert \le \kappa_1$.
\end{enumerate}
We assumed that the same constant $\kappa_1$ works in both 1) and 2). If this were not the case, then we can find a common upper-bound by merely choosing the maximum.
Observe that by appropriately adding and subtracting $\nabla_\theta Q(x,a;\theta)$, we get
\begin{multline} \label{gradQ1_1}
\lVert g(x,a,y,\theta) - g(x',a',y',\theta') \rVert \le \lVert ( (r(x,a) - r(x',a') + \\ \alpha \max \limits_{\overline{a} } Q(y,\overline{a}; \theta)  - \alpha \max \limits_{\overline{a} } Q(y',\overline{a}; \theta') - Q(x,a;\theta) + Q(x',a';\theta') )  \\
\times \nabla_\theta Q(x,a;\theta) \rVert + \lVert (r(x',a') + \alpha \max \limits_{\overline{a} } Q(y',\overline{a}; \theta') - Q(x',a';\theta') )
\\ \times (\nabla_\theta Q(x',a';\theta') -  \nabla_\theta Q(x,a;\theta))  \rVert.
\end{multline}

We can use $\kappa_1$ and Lemma~\ref{online_lemma_gradQ} to simplify \eqref{gradQ1_1}, we get
\begin{multline}\label{gradQ1_2}
\lVert g(x,a,y,\theta) - g(x',a',y',\theta') \rVert \le 2 \kappa_1^2 + \\ \kappa_1 L(\lVert x - x' \rVert + \lVert a - a' \rVert + \lVert \theta - \theta' \rVert).
\end{multline}
We obtain the lemma by defining $\kappa \coloneqq \max\{2 \kappa_1^2,  \kappa_1 L\}.$
\end{proof}

\textit{Let us now discuss a recipe for choosing the warm-up period.}
Recall that
{\footnotesize
\begin{equation*}
       \lim \limits_{t \to \infty} \frac{1}{M}\sum \limits_{j=1}^M \left\lVert \max \limits_{a' \in  \mathcal{A}}Q(X'_{j,t}, a'; \tton{t^-}) - \max \limits_{a' \in  \mathcal{A}}Q(X'_{j,t}, a'; \tton{t}) \right\rVert = 0,
\end{equation*} }
from Lemma~\ref{target_lemma4}. Combining this with Lemma~\ref{target_Q_bounded} (boundedness of $Q$ and $\nabla Q$), we can choose a warm-up period $T_w$ for a given $\epsilon > 0$, such that
\begin{equation} \label{eq_warmup}
\begin{split}
    \frac{1}{M}\sum \limits_{j=1}^M \left\lVert \left[ \max \limits_{a' \in  \mathcal{A}}Q(X'_{j,t}, a'; \tton{t^-}) - \max \limits_{a' \in  \mathcal{A}}Q(X'_{j,t}, a'; \tton{t}) \right] \right. \\  \left. \nabla_\theta Q(X_{j,t}, A_{j,t}; \tton{t}) \right\Vert \le \epsilon,
\end{split}
\end{equation}
for $t \ge T_w$. Note that the choice of $T_w$ is sample path dependent (realization of the experiment). We are now ready to state the main result of this section.
\begin{theorem} \label{online_tm}
{\footnotesize
\begin{multline} \label{eq_main_conclusion_divergence}
\left\lVert \tton{T_w+ T} - \twon{T_w + T} \right\rVert \le e^{\kappa\Gamma} \times  \sum \limits_{t=T_w}^{T_w + T - 1} \gamma_t \times \\ \left[\epsilon+ \frac{1}{M}\sum \limits_{j=1}^M \kappa \left(1 +  \left\lVert X_{j,t} - \hat{X}_{j,t} \right\rVert + \left\lVert A_{j,t} - \hat{A}_{j,t} \right\rVert \right) \right],
\end{multline}}
where $T_w$ is chosen such that \eqref{eq_warmup} holds and $\Gamma \coloneqq \sum \limits_{t=T_w}^{T_w + T - 1} \gamma_t$.
\end{theorem}
\begin{proof}
We begin by observing that
\begin{equation}
\label{online_thm_eq1}
\lVert \tton{T_w+ T} - \twon{T_w + T} \rVert \le \sum \limits_{t=T_w}^{T_w + T - 1} \gamma_t \lVert \gton{t} - \gwon{t} \rVert.
\end{equation}
It follows from \eqref{eq_warmup} that
{\footnotesize
\begin{multline}
\label{online_thm_eq2}
    \lVert \tton{T_w+ T} - \twon{T_w + T} \rVert \le \sum \limits_{t=T_w}^{T_w + T - 1} \gamma_t \left( \epsilon + \right. \\ \left. \frac{1}{M}\sum \limits_{j=1}^M \lVert g(X_{j,t}, A_{j,t}, X'_{j,t}, \tton{t}) - g(\hat{X}_{j,t}, \hat{A}_{j,t}, \hat{X}'_{j,t}, \twon{t}) \rVert \right),
\end{multline}
}
where $g$ is defined in the statement of Lemma~\ref{online_lemma_gradQ1}. Further, from the same lemma we obtain
{\footnotesize
\begin{multline}
\label{online_thm_eq3}
\lVert \tton{T_w+ T} - \twon{T_w + T} \rVert \le \sum \limits_{t=T_w}^{T_w + T - 1} \gamma_t \left( \epsilon + \right. \\ \left. \frac{1}{M}\sum \limits_{j=1}^M\kappa \left(1+ \lVert X_{j,t} - \hat{X}_{j,t} \rVert + \lVert A_{j,t} - \hat{A}_{j,t} \rVert + \lVert \tton{t} - \twon{t} \rVert \right) \right).
\end{multline}}
We can further reduce \eqref{online_thm_eq3} to
{\footnotesize
\begin{multline}
\label{online_thm_eq4}
\lVert \tton{T_w+ T} - \twon{T_w + T} \rVert \le \sum \limits_{t=T_w}^{T_w + T - 1} \gamma_t \\ \left( \epsilon + \frac{1}{M}\sum \limits_{j=1}^M\kappa \left(1+ \lVert X_{j,t} - \hat{X}_{j,t} \rVert + \lVert A_{j,t} - \hat{A}_{j,t} \rVert \right) \right) \\  + \sum \limits_{t=T_w}^{T_w + T - 1} \gamma_t \lVert \tton{t} - \twon{t} \rVert .
\end{multline}
}
The statement of the theorem now directly follows from the discrete version of Gronwall's inequality \cite{borkar2009stochastic}.
\end{proof}
If the algorithms --- with and without a target network --- explore radically different state and action subspaces in the online learning phase, then the minibatches will look radically different as well. This means that $\frac{1}{M}\sum \limits_{j=1}^M \kappa \left(1 +  \left\lVert X_{j,t} - \hat{X}_{j,t} \right\rVert + \left\lVert A_{j,t} - \hat{A}_{j,t} \right\rVert \right)$ in the right hand side of \eqref{eq_main_conclusion_divergence}, in the statement of Theorem~\ref{online_tm}, will be large. This, along with the learning rate, controls the divergence of $\lVert \tton{} - \twon{} \rVert$. \emph{Intuitively speaking, different representations are learned by exploring different state and action subspaces.} Equation \eqref{eq_main_conclusion_divergence} of Theorem~\ref{online_tm} provides the rate at which the policies diverge. Finally, it must be noted that using a target network does not guarantee that interesting subspaces will be explored for learning.

\section{Role of target networks in Double Deep Q-Learning}
We will now explore the difference between DDQN and DQN. 
Recall the DQN update \eqref{eq_dqn}, where the average loss gradient is given by \eqref{eq_l_t_derivative}. 

Let us focus on one of the loss terms: 
\begin{equation}\label{eq_Bellman_noidx}
\left( R + \alpha \max \limits_{a' \in  \mathcal{A}}Q(X', a'; \theta_{t^-}) - Q(X, A; \theta_t) \right).
\end{equation} Note that we have omitted the indices for $R, X, A$ and $X'$ to simplify notation. In \cite{van2016deep}, the authors claim that the $\max \limits_{a' \in \mathcal{A}}Q(X', a'; \theta_{t^-})$ term in the loss gradient may lead to DQN weight-updates that overestimate the optimal Q function (action-value function). To overcome this issue, they propose replacing it with $Q\left(X', \underset{a' \in \mathcal{A}}{\text{argmax}} Q(X', a'; \theta_t); \theta_{t^-} \right)$, in the loss-gradient. Colloquially speaking, they propose that the optimal action for the next state $X'$ is picked using $\theta_t$, but is evaluated using $\theta_{t^-}$ (the target network). \emph{The use of a target network for ``action-evaluations'' is supposed to reduce action-value function overestimation}. The authors draw their intuitions from \cite{hasselt2010double}. They call this variant the Double Deep Q-Network (DDQN), and its update is given by \cite{van2016deep}:
\begin{equation}
\label{eq_ddqn}
\theta_{t+1} = \theta_t -  \gamma_t \nabla_\theta \ell^D_t, \text{ where}
\end{equation}
\begin{multline*}
      \nabla_\theta \ell_t^D = - \frac{1}{M} \sum \limits_{j=1}^M \Bigg( R_{j,t} + \alpha  \\ \left. Q \left(X'_{j,t}, \underset{a' \in  \mathcal{A}}{\text{argmax}} Q(X'_{j,t}, a'; \theta_t); \theta_{t^-} \right) - \right. \\  Q(X_{j,t}, A_{j,t}; \theta_t) \Bigg) \nabla_\theta Q(X_{j,t}, A_{j,t}; \theta_t).
\end{multline*}

Let us get back to the simple Bellman error term given by \eqref{eq_Bellman_noidx}. From Lemma~9 of \cite{ramaswamy2021dqn}, we get that $Q(\cdotp, \cdotp; \theta)$ is twice continuously differentiable in the $\theta$ coordinate. Hence, it is locally Lipschitz continuous in that component. The local Lipschitzness can be made global by restricting to sample path dependent compact sets $\eS_c \subset \eS$ and $\mathcal{K} \subset \mathbb{R}^d$. The compact sets $\eS_c$ and $\mathcal{K}$ are such that $x_t \in \eS$ and $\theta_t \in \mathcal{K}$ for $t \ge 0$. We therefore get
\begin{multline}
\label{eq_Q_Lipschitz}
\bigg\lvert Q \left(X'_{j,t}, \underset{a' \in  \mathcal{A}}{\text{argmax}} Q(X'_{j,t}, a'; \theta_t); \theta_{t^-} \right) - \\
Q \left(X'_{j,t}, \underset{a' \in  \mathcal{A}}{\text{argmax}} Q(X'_{j,t}, a'; \theta_t); \theta_t \right) \bigg\rvert \le L \lVert \theta_t - \theta_{t^-} \rVert,
\end{multline}
where $L$ is a sample path-dependent Lipschitz constant.
In what follows, we show that $\lim \limits_{t \to \infty} \lVert \theta_{t^-} - \theta_t \rVert = 0$. 

To show that $\lim \limits_{t \to \infty} \lVert \theta_{t^-} - \theta_t \rVert = 0$, we first observe that the target and DQN networks are synchronized every $T$ steps. Hence,
\begin{equation} \label{eq_theta_diff}
\lVert \theta_t - \theta_{t^-} \rVert \le \sum \limits_{s = t-T}^{t-1} \gamma_s \lVert \nabla_\theta \ell^D_t \rVert.
\end{equation}
Observe that it is now sufficient to show that $\sup \limits_{t \ge 0} \lVert \nabla_\theta \ell^D_t \rVert < \infty$ a.s. This is because, $\lim \limits_{t \to \infty} \sum \limits_{s = t-T}^{t-1} \gamma_s = 0$ as a consequence of assumption (A3) -- $\gamma_t \to 0$ as $t \to  \infty$. In particular, the RHS of \eqref{eq_theta_diff} $\to 0$. In order to show $\sup \limits_{t \ge 0} \ \lVert \nabla_\theta \ell^D_t \rVert < \infty$ a.s., we make the following observations. 
\begin{enumerate}
\item $\sup \limits_{\theta \in \mathcal{K}} \ \sup \limits_{x \in \eS_c}\ \sup \limits_{a \in \eA} \lvert Q(x,a; \theta) \rvert \le C$, for some sample path dependent constant $C < \infty$, a direct consequence of Lemma~7 from \cite{ramaswamy2021dqn}.
\item $\sup \limits_{\theta \in \mathcal{K}} \ \sup \limits_{x \in \eS_c}\ \sup \limits_{a \in \eA} \lVert \nabla_\theta Q(x,a; \theta) \rVert \le C$, from the continuity of $\nabla_\theta Q$.
\item $\sup \limits_{x \in \eS_c}\ \sup \limits_{a \in \eA} \lvert r(x,a) \rvert \le C$, from the continuity of $r$, assumption (A4).
\end{enumerate}
In the above, without loss of generality, we have assumed a common bounding constant. One can work with the maximum of the bounding constants. Otherwise, the three observations yield that $\sup \limits_{t \ge 0} \lVert \nabla_\theta \ell_t^D \rVert \le 3C^2 < \infty$.

\begin{flushleft}Let us consider the term $Q \left(X'_{j,t}, \underset{a' \in  \mathcal{A}}{\text{argmax}} Q(X'_{j,t}, a'; \theta_t ); \theta_t \right)$ from $\nabla_\theta \ell_t^D$ of the DDQN update given by \eqref{eq_ddqn}. In this term, let us fix $A_t \coloneqq \underset{a' \in  \mathcal{A}}{\text{argmax}} Q(X'_{j,t}, a'; \theta_t ),$ then $Q \left(X'_{j,t}, A_t; \theta_t \right) = \max \limits_{a' \in  \mathcal{A}} Q(X'_{j,t}, a'; \theta_t)$. This allows us to rewrite the DDQN update as
\begin{equation}
\label{eq_ddqn_1}
\theta_{t+1} = \theta_t - \gamma_t (g_t + \epsilon_t),
\end{equation}
where $g_t \coloneqq  - \frac{1}{M} \sum \limits_{j=1}^M \bigg( R_{j,t} + \alpha \max \limits_{a' \in  \mathcal{A}} Q(X'_{j,t}, a'; \theta_t) -$ $ Q(X_{j,t}, A_{j,t}; \theta_t) \bigg)$ $\nabla_\theta Q(X_{j,t}, A_{j,t}; \theta_t)$, and $\epsilon_t \coloneqq$ $ \alpha \Bigg( \max \limits_{a' \in  \mathcal{A}} Q(X'_{j,t}, a'; \theta_t) - Q \bigg(X'_{j,t}, A_t; \theta_t ); \theta_{t^-} \bigg) \Bigg)$ $\nabla_\theta Q(X_{j,t}, A_{j,t}; \theta_t)$.

The above rewritten DDQN is obtained by adding and subtracting $\gamma_t \frac{1}{M} \sum \limits_{j=1}^M \alpha \max \limits_{a' \in  \mathcal{A}} Q(X'_{j,t}, a'; \theta_t) \times \nabla_\theta Q(X_{j,t}, A_{j,t}; \theta_t)$ to the right hand side of \eqref{eq_ddqn}, followed by grouping terms into $g_t$ and $\epsilon_t$.\end{flushleft}

 We previously showed that 
$
\lim \limits_{t \to \infty} \bigg\lvert  \max \limits_{a' \in  \mathcal{A}} Q(X'_{j,t}, a'; \theta_t) - Q \bigg(X'_{j,t}, \underset{a' \in  \mathcal{A}}{\text{argmax}} Q(X'_{j,t}, a'; \theta_t ); \theta_{t^-} \bigg) \Bigg\rvert = 0,
$
and that $\sup \limits_{t \ge 0} \ \lVert \nabla_\theta Q(X_{j,t}, A_{j,t}; \theta_t) \rVert < \infty$ a.s. 
Putting these together, we get that $\lim \limits_{t \to \infty}\epsilon_t = 0$, and that almost surely \eqref{eq_ddqn_1} has the same limit as
\begin{equation}
\label{eq_ddqn_2}
\theta_{t+1} = \theta_t - \gamma_t g_t.
\end{equation}
\emph{We conclude that the advantage of DDQN over DQN, with respect to action-value overestimation, is only transient. The advantage disappears asymptotically. This suggests that we may discard the target network after an initial warm-up phase chosen to satisfy \eqref{eq_warmup}.}

\section[Numerical Results]{Numerical Results\footnote{\href{https://github.com/AntonJoha/ddqn_no_target_network-}{Github link for experiments}}}

We apply our theory to solve the CartPole and LunarLander problems from the Gymnasium library~\cite{gym}. 
The goal in the former is to balance a pole attached - via an unactuated joint - to a cart. The goal in the latter is to land a lunar pod on a simplified moon surface.
We are using the standard reward and finish conditions for both scenarios (see~\cite{gym}).
In the CartPole case, this means balancing the pole for 500 environment steps (the model is rewarded 1 point for every step that the pole is balanced), while in the LunarLander case, the goal is to score over 200 points (the model is rewarded for landing and penalized for inefficiency and crashing). We evaluated the agent every 5 episodes by averaging the rewards across 5 evaluation runs. If the finish condition is satisfied 20 times in a row, the training is deemed successful and stopped. 

In Theorem~\ref{online_tm}, we showed that there exists a time step $T_w$ after which training can continue without the target network. In particular, discarding the target network after this point does not affect the quality of the found policy. We call $T_w$ the \emph{stabilization point}. In~\cite{alexthesis} we have performed experiments around finding the stabilization point empirically. We compared the performance of an `` eventual targetless DQN'' with a ``targeted DQN''. In this section, we will compare eventual targetless DQN to DDQN.

For our experiments we run the traditional version of DDQN with a target network upto a certain time $T_w$. Then, we run two branches one as before, another where we drop the target network from DDQN. Once the target network is dropped in second branch, it becomes a ``targetless DQN''. We used a neural network with a single hidden layer of 128 neurons for both CartPole and LunarLander. We used the Truncated Gaussian Error Linear Unit (TGeLU) as our activation function~\cite{ramaswamy2023framework}. Further, we used the same learning rate (starting at 0.003 and scaling down using polynomial decay every 100 episodes) and the same epsilon (starting at 0.99 and scaling down using exponential decay, with a decay rate of 0.997) for both problems. The replay buffer in both instances had a size of 50 000, and the batch size was 256. 

\begin{figure}[h]
\centering
\includegraphics[width=.45\textwidth]{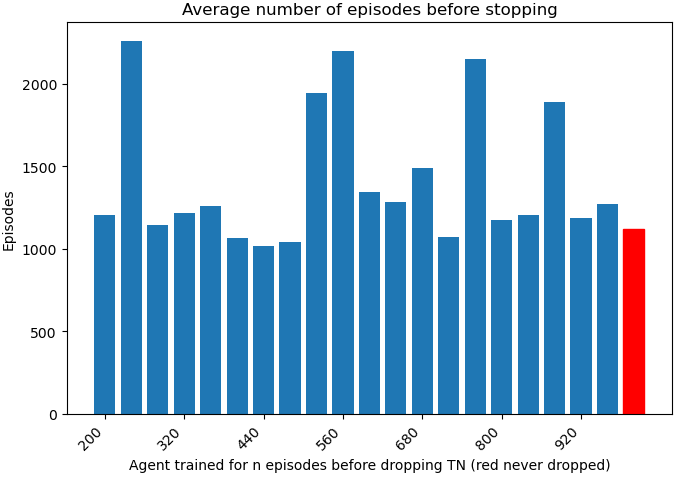}
\caption{Average number of episodes before completion for LunarLander, the red bar denotes DDQN training. The average is taken over $5$ experimental runs.}
\label{fig:num_episode_lunar_average}
\end{figure}

\begin{figure}[h]
\centering
\includegraphics[width=.45\textwidth]{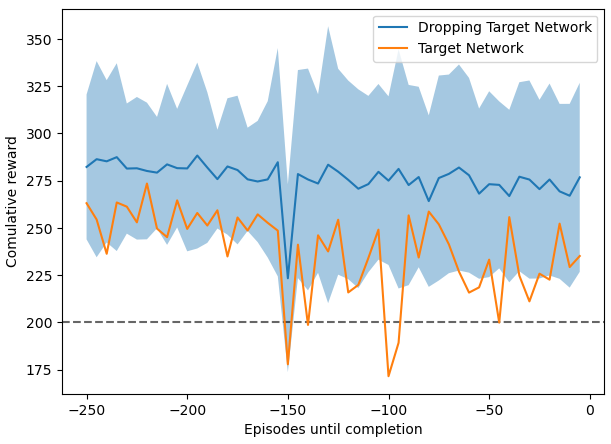}
\caption{Along x-axis we plot the number of episodes before termination for LunarLander ($-100$ means $100$ episodes before termination). The blue line shows the mean over all runs of the targetless DQN, the orange line shows the average performance of DDQN. The spread covers $\pm$ one standard deviation around the mean. The graph shows the result over $5$ random runs.}
\label{fig:average_lunar_seed}
\end{figure}

We empirically found that the CartPole case generally required \emph{very few} episodes with the target network to guarantee good training. We saved the model weights from episode 60, every 20 episodes up to 500; \emph{all of them successfully trained}. Table \ref{tab:num_episodes_cartpole} shows the number of episodes before the training was deemed a success.
Figure \ref{fig:num_episode_lunar_average} shows the average number of episodes needed to train the DDQN and the ``eventually targetless DQN. Along x-axis, we plot the episode number when the target network is dropped. The number of training episodes are roughly similar to DDQN except in some cases. Further, the target network can be dropped roughly after 20\% of the training is complete. Empirically we found that $T_w \approx 250$ for the LunarLander. 
A given run of the experiment determines \emph{when} it is possible to drop the target network since different state-action pairs are loaded into the replay buffer in different sample runs. Another contributing factor is the exploration parameter - the number of random exploratory actions taken during training.
Additionally, Figure \ref{fig:average_lunar_seed} shows that the average rewards achieved after training is better when the target network is removed. This figure is related to the lunar lander problem, however, similar results were seen for the cartpole problem as well. This seems to suggest that one can safely drop the target network without impact on optimality, \emph{saving computational resources while achieving better rewards}.

These results support our theory, although we concur that $T_w$ is problem-dependent, and even on the specific run; as such, we currently have no general formula for when it is possible to drop the target network.

\begin{table}[h]
\centering
\caption{Number of episodes required for successful training in the CartPole problem as a function of when the target network was dropped. It took DDQN 1930 episodes to successfully train.}
\label{tab:num_episodes_cartpole}
\begin{tabular}{cc}
\toprule
\makecell{Dropped after $n$ \\ (episodes)} & \makecell{Episodes until \\ completion} \\ 
\midrule
80  & 1490 \\ 
120 & 3120 \\ 
160 & 3520 \\ 
200 & 3155 \\ 
240 & 2730 \\ 
\midrule 
280 & 1770 \\ 
320 & 2000 \\ 
360 & 1860 \\ 
400 & 3405 \\ 
440 & 3310 \\ 
480 & 795  \\ 
\bottomrule
\end{tabular}
\end{table}

\section{Conclusions} \label{sec:conclusions}

We formally analyzed the role of a target network in Deep Q-Learning. Target networks were originally introduced to address the moving-target problem and enhance numerical stability during training; However, they incur significant overhead, and reducing or even eliminating their use is desirable.

To summarize, the analysis suggests it is safe to omit a target network when stability can be guaranteed via other means. This is because we showed that a target network has no effect on the optimality of the final policy. Further, we show that DDQN and DQN are asymptotically equivalent. Finally, we conducted experiments with DDQN, retaining the target network during an initial training phase, followed by continued training without it. Interestingly, the average reward when dropping the target network after warm-up resulted in a better average reward. We conclude that the target network is not required throughout the entire training process.

\addtolength{\textheight}{-12cm}   




\bibliographystyle{IEEEtran} 
\bibliography{references}

\end{document}